%% file: main.tex
\documentclass{article}

\ifdefined\pdfminorversion
\fi
\usepackage{arxiv}
\usepackage[T1]{fontenc}
\usepackage{amsmath,amssymb}
\usepackage{graphicx}
\usepackage{booktabs}
\usepackage[font=small,labelfont=bf,labelsep=period]{caption}
\usepackage[shortlabels,inline]{enumitem}
\usepackage{algorithm}
\usepackage{algpseudocode}
\usepackage[numbers,sort&compress]{natbib}
\usepackage{microtype}
\usepackage{placeins}
\usepackage[hidelinks]{hyperref}

\title{PRUDENT-Nav: A Deliberative Harness for Reliable Lifelong Embodied Navigation}
\author{%
  Mingjie han\textsuperscript{1}\quad
  Tongyun Li\textsuperscript{1}\quad
  MingYang Yin\textsuperscript{1}\quad
  Hanzhe Yao\textsuperscript{1}\quad
  Jiaao Yu\textsuperscript{1}\quad
  Yang Gao\textsuperscript{2}\quad
  Yang Li\textsuperscript{1}\\[4pt]
  \normalfont\small
  \textsuperscript{1}East China Normal University\qquad
  \textsuperscript{2}South China University of Technology
}
\date{}
\renewcommand{\shorttitle}{PRUDENT-Nav}
\hypersetup{
  pdftitle={PRUDENT-Nav: A Deliberative Harness for Reliable Lifelong Embodied Navigation},
  pdfauthor={Mingjie han, Tongyun Li, MingYang Yin, Hanzhe Yao, Jiaao Yu, Yang Gao, Yang Li}
}

\begin{document}
\raggedbottom
\maketitle

\input{sec/0_abstract}

\par\noindent
\begin{minipage}{\textwidth}
  \centering
  \includegraphics[width=.75\linewidth]{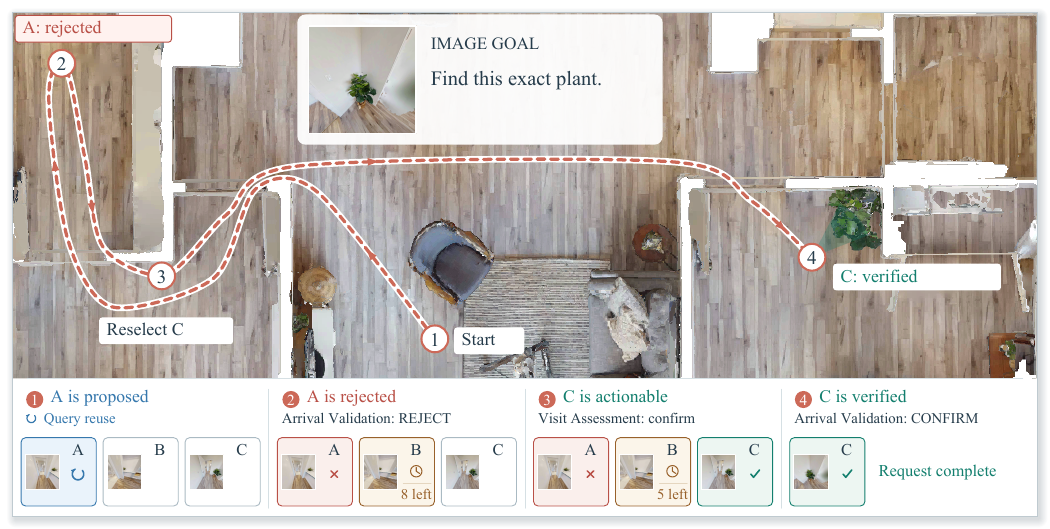}
  \captionsetup{hypcap=false}
  \captionof{figure}{\textbf{Verification changes the ongoing search.}
A historical candidate A is revisited but rejected
by fresh arrival evidence, triggering snapshot
exclusion and object cooldown. PRUDENT-Nav
then assesses and grounds candidate C, and
confirms completion from a new close-up view.}
  \label{fig:teaser}
\end{minipage}
\par

\input{sec/1_intro}

\input{sec/2_related}
\input{sec/3_approach}
\input{sec/4_exper}

\FloatBarrier
\input{sec/5_limitations}
\input{sec/6_conclusion}
\input{sec/7_llm}

\FloatBarrier
\bibliographystyle{ieeenat_fullname}
\bibliography{main}

\end{document}

%% file: sec/0_abstract.tex
\begin{abstract}
Lifelong embodied navigation requires agents to accomplish successive goals under incomplete scene observations while accumulating and reusing experience across tasks. Although existing navigation systems can retrieve plausible goal candidates from scene memory, such candidates do not necessarily provide appropriate viewpoints for inspection or sufficient evidence for task completion. Moreover, verification failures should inform subsequent decisions rather than merely terminate individual attempts. To address these challenges, we propose PRUDENT-Nav, a deliberative navigation harness that integrates verification feedback into a closed-loop decision-making process. Specifically, a Verification-Gated Decision Loop (VGDL) coordinates candidate assessment, goal-conditioned viewpoint grounding, and arrival validation, where rejection updates candidate eligibility and guides subsequent search and recovery. Dual-Perspective Episodic Memory (DPEM) maintains a Query Bank of confirmed request–stop associations and Scene Notes of candidate-specific verification findings, enabling conditional experience reuse across tasks. Cost-Aware Exploration (CAE) further balances frontier potential against navigation cost to improve exploration efficiency. On GOAT-Bench, PRUDENT-Nav achieves 81.65\% SR and 55.50\% SPL, surpassing the strongest reported SR among the compared methods by 4.05\% . Under the stricter 0.25 m success criterion, it improves the best reported SR and SPL by 13.89\% and 10.67\%, respectively. PRUDENT-Nav further achieves 81.10\% SR on HM3D-v2 and 63.35\% SR on HM3D-OVON, exceeding the highest reported SR among the compared methods by 0.30\% and 4.05\%, respectively. Extensive ablations demonstrate the complementary benefits of verification-driven decisions, episodic memory, and cost-aware exploration.
\end{abstract}

%% file: sec/1_intro.tex
\section{Introduction}
\label{sec:intro}

Lifelong embodied navigation requires an agent to accomplish successive requests in a shared environment while accumulating knowledge for future tasks~\cite{Khanna_2024_CVPR}. These requests may specify object categories, describe particular instances, or provide reference images. As navigation proceeds, the agent must reason over incomplete and evolving scene knowledge, where previously observed objects may provide useful clues but do not necessarily satisfy the current request. Traditional memory-based navigation methods, such as 3D-Mem~\cite{yang20253dmem3dscenememory} and SCOPE~\cite{wang2026expandscopesemanticcognition}, organize accumulated observations for retrieval and exploration, enabling agents to navigate toward remembered locations and discover unexplored regions. However, retrieving a plausible candidate does not necessarily establish whether it is worth pursuing, where it should be inspected, or whether the goal has been achieved.

\begin{figure}[!htbp]\centering
\includegraphics[width=.60\linewidth,trim=14bp 10bp 17bp 12bp,clip]{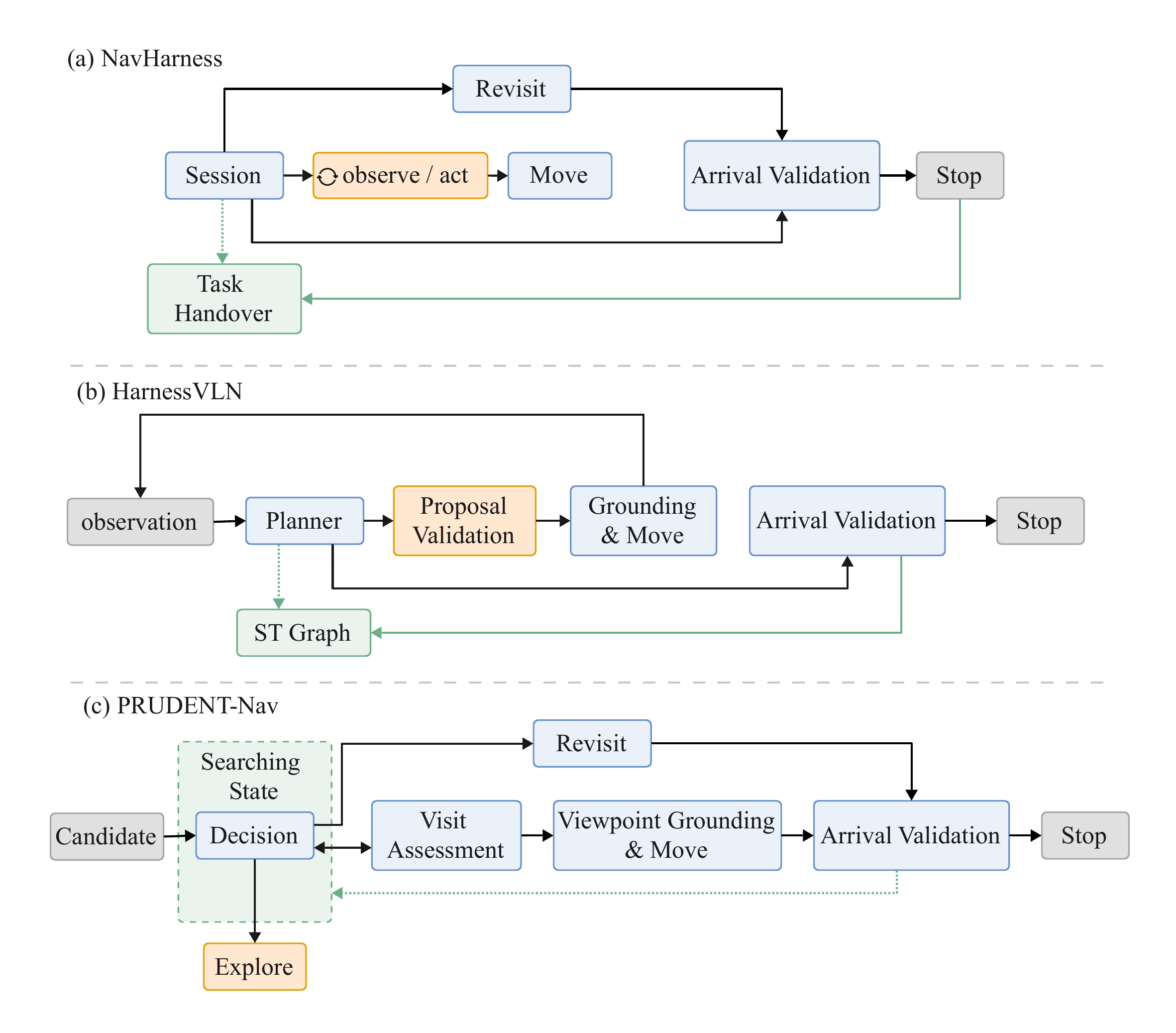}
\caption{\textbf{Verification and search-state control.} \textbf{Top:} NavHarness~\cite{zhao2026navharnesslifelongembodiednavigation} coordinates navigation sessions, completion checks and task handovers. \textbf{Middle:} HarnessVLN~\cite{chen2026harnessvlnunifyingtrainingfreeembodied} validates general proposals and updates an ST Graph from execution feedback. \textbf{Bottom:} PRUDENT-Nav adds target-object Visit Assessment and verification-triggered eligibility updates: rejected snapshots are excluded for the current request and associated objects are temporarily suspended from selection.}\label{fig:harnessflow}
\end{figure}

More recently, navigation harnesses have emerged as an approach to coordinating foundation-model reasoning, external memory, navigation tools, and execution feedback. By organizing model proposals and tool interactions through explicit control procedures, these systems provide a flexible framework for extended navigation processes. As illustrated in Figure~\ref{fig:harnessflow}, NavHarness~\cite{zhao2026navharnesslifelongembodiednavigation} incorporates completion checking and carries navigation experience through task handovers and recovery records. HarnessVLN~\cite{chen2026harnessvlnunifyingtrainingfreeembodied} validates proposed operations against semantic, geometric, and progress evidence, while using failure annotations to inform subsequent spatial retrieval. These advances demonstrate how verification and feedback can be integrated into navigation harnesses.

Nevertheless, incorporating verification does not fully resolve how its outcomes should govern the ongoing search. A remembered candidate may justify further investigation, yet fresh observations after arrival may reveal that it does not satisfy the current request. In this case, rejection should not merely produce a negative verdict; it should alter the candidate's eligibility and influence subsequent target selection. Moreover, historical navigation outcomes may support later decisions, but their applicability must be reconsidered under each new request. This motivates a central question: \emph{how can verification govern candidate eligibility, subsequent search decisions, and experience reuse throughout lifelong navigation?}

To address this question, we propose \textbf{PRUDENT-Nav},
a \textbf{verification-driven closed-loop navigation harness}
built around a frozen vision--language model.
The harness makes decisions over an evolving search state,
selecting a candidate for investigation, an exploration
frontier, or a reusable historical stopping pose.
A selected candidate is assessed before navigation,
grounded to an executable checking viewpoint, and verified
using fresh arrival observations.
Rejection updates candidate eligibility and reopens search,
while confirmation completes the current request and
records reusable experience.
We realize this workflow through a
\textbf{Verification-Gated Decision Loop (VGDL)},
using observed object surfaces for category and description
goals and image correspondences for reference-image goals
to construct checking viewpoints.
\textbf{Dual-Perspective Episodic Memory (DPEM)}
retains confirmed request--stop associations and attributed
verification findings for conditional reuse, without
bypassing current completion checks.
When further observations are needed,
\textbf{Cost-Aware Exploration (CAE)} balances frontier
potential against travel cost and maintains continuity
of valid unfinished exploration targets.

Our main contributions are summarized as follows:
\begin{itemize}
    \item We propose a \textbf{verification-driven navigation
    harness} for lifelong embodied navigation. The framework
    connects evidence to navigation decisions through
    candidate-level verification gates, rejection-triggered
    search-state updates, and request-conditioned experience
    reuse, enabling continuous decision revision across
    successive navigation tasks.

    \item We instantiate this framework as \textbf{PRUDENT-Nav},
    integrating a Verification-Gated Decision Loop (VGDL)
    for candidate assessment, viewpoint grounding, and
    verification-based recovery; Dual-Perspective Episodic
    Memory (DPEM) for conditional reuse of historical
    experience; and Cost-Aware Exploration (CAE) for
    efficient and consistent exploration.

    \item We achieve \textbf{state-of-the-art success rate}
    among the compared methods on the evaluated GOAT-Bench
    subset, attaining 81.65\% SR and 55.50\% SPL. Extensive ablations and behavioral
    analyses further demonstrate the effectiveness of
    the proposed framework.
\end{itemize}

%% file: sec/2_related.tex
\section{Related Work}
\label{sec:related}

\textbf{Object-goal navigation.}
GOAT-Bench~\cite{Khanna_2024_CVPR} evaluates
sequential category, description, and image goals,
while UniGoal~\cite{Yin_2025_CVPR} unifies
multimodal goal grounding.
Representations include snapshot-based
memory in 3D-Mem~\cite{yang20253dmem3dscenememory},
potential-guided exploration in
SCOPE~\cite{wang2026expandscopesemanticcognition},
3D scene graphs in
SG-Nav~\cite{yin2024sg} and
MSGNav~\cite{huang2026msgnavunleashingpowermultimodal},
hierarchical observations in
ObsGraph~\cite{lee2026obsgraphhierarchicalobservationrepresentation},
and metric-semantic topology in
SSTG-Nav~\cite{peng2026sstgnavmetricgroundedspatialsemantictopological}.
HIMM~\cite{li2026himmhumaninspiredlongtermmemory}
models long-term memory, while
ReEXplore~\cite{zhang2025reexploreimprovingmllmsembodied}
and IVAM-Nav~\cite{huang2026lifelongsmallobjectnavigationchanging}
address experience reuse and changing layouts.
HGR~\cite{chen2026hypothesisgraphrefinementhypothesisdriven}
refines exploration hypotheses;
RetroNav~\cite{tu2026retronavscenegroundedretrospectionretry}
supports retrospective retries.
IEVE~\cite{Lei_2024_CVPR},
CLOSER~\cite{wu2026closerevidenceawareactivevisual},
and DRIVE-Nav~\cite{gao2026drive}
incorporate visual inspection or verification.
SysNav~\cite{zhu2026sysnav}
coordinates semantic reasoning, navigation,
and control. In contrast, PRUDENT-Nav uses
candidate-level verification feedback to
govern subsequent search and supports
request-conditioned experience reuse.

\textbf{Navigation harnesses.}
Harnesses coordinate model reasoning, memory,
tools, and execution feedback.
VISTA and Thea~\cite{han2026vistavisualharnessreasoning,
wang2026harnessembodiedagents}
explore visual and embodied-tool workflows,
while AgenticNav, HAM-VLN, SuperNav, and
NavGPT-3~\cite{li2026agenticnavzeroshotvisionandlanguagenavigation,
liu2026hamvlnharnessinghierarchicalagentic,
zhang2026supernavagenticnavigationtask,
zhou2026navgpt3harnessingcontexthierarchical}
organize grounded tools, spatial memory,
and hierarchical control.
HarnessVLN~\cite{chen2026harnessvlnunifyingtrainingfreeembodied}
integrates operation validation and
evidence-based stopping.
NavHarness variants~\cite{shi2026navharnessadaptivegoalsagentic,
zhao2026navharnesslifelongembodiednavigation}
incorporate local-goal verification,
history management, and task handovers.
EvoLife~\cite{sheng2026askevolveunifiedharness}
combines interaction with place-grounded memory.
These systems highlight execution feedback,
raising questions about how rejected candidates
affect decisions and how historical evidence
should be reused.
PRUDENT-Nav couples visit assessment,
arrival-triggered candidate eligibility updates,
and conditional cross-task memory reuse.

%% file: sec/3_approach.tex
\section{Method}\label{sec:contract}

\subsection{Verification-driven Navigation Harness}
\label{sec:harnessdefinition}

We define a navigation harness $\mathcal H$ as a
runtime coordinating a fixed vision--language model,
memory, and navigation tools. At round $t$ of request $k$, it determines a control action from the request $q_k$, scene memory $S_{k,t}$, observation $o_{k,t}$, historical experience $E_{k,t}$, candidate eligibility state $\sigma_{k,t}$, and verification feedback $f_{k,t}$:
\begin{equation}
a_{k,t}=\mathcal H(
q_k,S_{k,t},o_{k,t},E_{k,t},
\sigma_{k,t},f_{k,t}).
\label{eq:harnessfeedback}
\end{equation}
Here, $a_{k,t}\in\{\mathsf{E},\mathsf{S}\}$
denotes continuing navigation or stopping.
Continuation involves candidate investigation,
historical revisits, or frontier exploration
(Fig.~\ref{fig:harnessflow}).
Scene memory and historical experience are
updated from execution and verification feedback.
Both memory and agent pose persist across requests,
with $\mathcal M_{k+1,0}=\mathcal M_{k,T_k}$,
where $\mathcal M=(S,E)$ and $T_k$ is the
terminal round of request $k$.

Verification governs subsequent decisions.
After reaching a checking viewpoint, the harness
evaluates the fresh observation $o_{k,t+1}$
against the request and candidate evidence
$e_{k,t}$, then updates candidate eligibility:
\begin{equation}
\begin{aligned}
f_{k,t+1}
    &=\mathcal V(q_k,o_{k,t+1};e_{k,t}),\\
\sigma_{k,t+1}
    &=\mathcal U_{\mathrm{elig}}
      (\sigma_{k,t},e_{k,t},f_{k,t+1}).
\end{aligned}
\label{eq:verificationloop}
\end{equation}
Here, $\sigma_{k,t}$ maintains request-scoped
snapshot eligibility and object cooldown states.
Feedback $f_{k,t+1}\in
\{\mathsf{C},\mathsf{R},\mathsf{U}\}$
indicates confirmation, rejection, or technical
non-verdict. Confirmation completes the request;
rejection excludes the checked snapshot and
temporarily suspends its associated object,
triggering reselection or exploration.
A technical non-verdict instead follows the
recovery procedure without semantic rejection.
The updated state informs the next decision,
closing the execution--verification--decision loop.

\subsection{PRUDENT-Nav Overview}
\label{sec:harnessoverview}

\begin{figure}[!htbp]
\centering
\includegraphics[width=\textwidth]{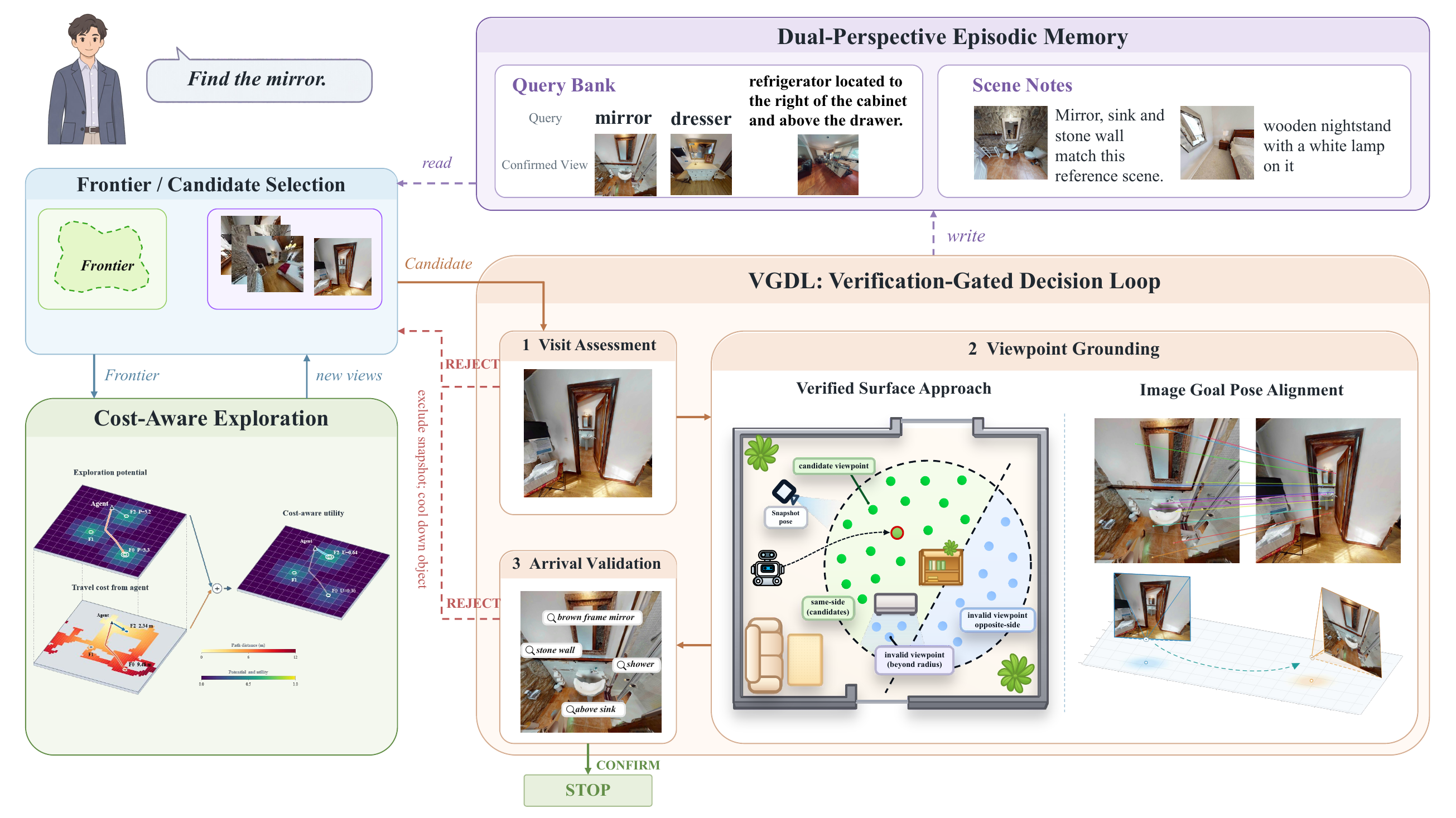}
\caption{\textbf{PRUDENT-Nav overview.}
VGDL coordinates candidate assessment,
viewpoint grounding, and arrival validation,
with rejection triggering search-state updates.
DPEM supports cross-request experience reuse
through Query Bank and Scene Notes, while CAE
guides frontier selection when further
exploration is needed.}
\label{fig:method}
\end{figure}

As illustrated in Fig.~\ref{fig:method},
PRUDENT-Nav integrates three complementary
mechanisms. VGDL governs candidate investigation,
viewpoint grounding, and arrival validation,
allowing verification feedback to revise
subsequent navigation decisions.
DPEM enables request-conditioned reuse of
historical navigation experience, while CAE
balances exploration potential and travel cost
to guide frontier selection.
Together, these mechanisms connect navigation
decisions, execution feedback, and accumulated
experience across successive requests.

\subsection{Verification-Gated Decision Loop (VGDL)}\label{sec:evidenceloop}

As illustrated in Figure~\ref{fig:method}, the
Verification-Gated Decision Loop (VGDL) governs the
pursuit of selected candidates through three stages:
Visit Assessment, Viewpoint Grounding, and Arrival
Validation. The agent first evaluates whether a candidate
is worth visiting, then determines an executable stopping
viewpoint, and finally verifies the goal using fresh
observations upon arrival. Confirmation completes the
request, while rejection updates candidate eligibility
and returns control to subsequent target selection.

\paragraph{Visit Assessment.} \label{sec:visitassessment}
Visit Assessment evaluates the selected snapshot against the current request to determine whether the candidate is worth investigating.  An accepted candidate proceeds to Viewpoint Grounding, whereas rejection returns control to candidate selection without movement. This assessment gates candidate investigation rather than task completion, which requires fresh Arrival Validation.

\paragraph{Viewpoint Grounding.}
\label{sec:objecttarget}
Viewpoint Grounding converts an accepted candidate into an executable checking viewpoint, specifying where the agent should stop and which direction it should face. Rather than directly navigating to the candidate's recorded location, it constructs goal-conditioned destinations using \emph{Verified Surface Approach (VSA)} for category and description goals, or \emph{Image Goal Pose Alignment (IGPA)} for image goals.

\emph{VSA: from observed surfaces to an approach viewpoint.}
VSA selects reachable viewpoints near observed
object surfaces rather than directly using
snapshot positions or object centers.
Let $o,c,q\in\mathbb R^2$ denote the object center,
snapshot capture position, and candidate endpoint.
VSA samples walkable locations in observed free
space within radius $r_o$ and computes executable
paths to them. Filtering uses the actual
planner-returned endpoints $q$, which must
remain in observed free space and satisfy
\begin{equation}
(q-o)^\top(c-o)\geq 0,\qquad
\|q-o\|_2\leq r_o.
\label{eq:vsaregion}
\end{equation}

Returned endpoints are grouped into four-connected
regions before surface filtering. Each region
$G_j$ has a cell-balanced center $\mu_j$ to
reduce sampling-density bias, defining a radial
reference $b_j=o+r_o\operatorname{unit}_0(\mu_j-o)$,
where $\operatorname{unit}_0$ normalizes nonzero
vectors and returns zero otherwise.
To ensure surface proximity, valid endpoints
must additionally satisfy
\begin{equation}
\begin{aligned}
d_{\mathrm{surf}}(q)
&=\min_{(a,s)\in\mathcal W(q)}
\left[
d_{\mathrm{nav}}(q,a)
+\|\widetilde a_s-s\|_2
\right]\\
&\leq\delta_{\mathrm{VSA}}.
\end{aligned}
\label{eq:vsasurface}
\end{equation}
Here, $\mathcal W(q)$ contains valid reachable
approach-point and observed-surface pairs
$(a,s)$, subject to path and geometric gap
checks; $\widetilde a_s$ height-aligns $a$
with $s$. Unknown voxels are permitted along
the checked segment, and an empty
$\mathcal W(q)$ yields $d_{\mathrm{surf}}(q)=\infty$.

Among feasible endpoints, VSA prioritizes larger
connected regions, then minimizes
$\|q-b_{j(q)}\|_2+\beta\,\mathrm{Length}(\pi)$
with $\beta=0.1$.
The selected endpoint determines the stopping
position, with the heading facing the object center.

\emph{IGPA: from reference image to checking viewpoint.}
\label{sec:imagetarget}
For image goals, IGPA estimates a checking viewpoint by matching the reference image with a stored RGB-D snapshot, following established correspondence-based pose estimation methods~\cite{wasserman2023last}. Specifically, an existing feature matcher~\cite{edstedt2026romav2harderbetter} establishes correspondences between the two images. Valid correspondences are back-projected using the stored depth and camera intrinsics, and robust PnP~\cite{Ke_2017_CVPR} estimates the relative camera pose. Using the stored snapshot pose and calibrated camera extrinsics, the estimate is transformed into a target body position and heading, without requiring reference-image depth or a ground-truth goal pose. 

\paragraph{Arrival Validation and Recovery.}
\label{sec:arrivalfeedback}

Arrival Validation determines whether the current request has been satisfied using a fresh RGB observation captured at the reached viewpoint. The observation is evaluated against the request and the associated candidate snapshot. Unlike Visit Assessment, which determines whether a candidate is worth investigating, Arrival Validation determines whether the observed evidence is sufficient to complete the current request.
 
A \textsc{reject} verdict triggers two forms of feedback. First, the harness immediately updates the request-scoped search state: the checked snapshot is excluded from subsequent selection, and its associated object is temporarily suspended for $n_{\mathrm{cool}}$ selection rounds. These restrictions prevent repeated pursuit of the same rejected evidence while allowing the controller to reconsider alternative candidates or explore new regions within the remaining budget. The snapshot exclusion remains effective for the current request, whereas the object suspension expires after the cooldown. Second, the harness records the rejected candidate, its associated request, and the supporting validation observations in persistent Scene Notes. This preserves the reason for rejection as historical experience rather than treating it as a permanent exclusion across tasks.
 
A \textsc{confirm} verdict authorizes completion of the current request and also produces persistent records. The harness stores the actual reached pose, together with the completed request, in Query Bank. This verified stopping pose can serve as a reusable navigation landmark for subsequent requests, potentially avoiding repeated exploration. Meanwhile, Scene Notes retain the confirmed candidate--request association and its supporting visual evidence. In this way, successful validation contributes both a reusable stopping location and candidate-specific scene knowledge.

\subsection{Dual-Perspective Episodic Memory (DPEM)}
\label{sec:historyreuse}

DPEM enables historical navigation experience to support subsequent decisions through request-conditioned reuse. Persistent memory is organized as
\begin{equation}
\mathcal M_{k,t}=(\mathcal S_{k,t},\mathcal X_{k,t}),
\qquad
\mathcal X_{k,t}=(\mathcal B_{k,t},\mathcal N_{k,t}),
\label{eq:memoryorganization}
\end{equation}
where $\mathcal S$ denotes accumulated scene memory, while $\mathcal B$ and $\mathcal N$ represent Query Bank and Scene Notes, respectively. Query Bank preserves confirmed request--stop associations, whereas Scene Notes retain candidate-specific verification findings with their original request and observation sources. Unlike request-scoped search restrictions, these records persist across successive requests.

\paragraph{Query Bank: historical stop reuse.}
For the current request $q_k$, the harness identifies historical requests whose requirements cover the current goal:
\begin{equation}
\mathcal R_k =
\{i<k \mid m(q_i,q_k)=1,\;v_i=1\},
\label{eq:historyreuse}
\end{equation}
where $m$ denotes model-judged directional requirement coverage, and $v_i$ indicates a valid online-confirmed stopping pose. When $\mathcal R_k$ is nonempty, the most recent eligible record $i^*=\max\mathcal R_k$ provides the actual recorded position and heading for a direct revisit. The revisit bypasses ordinary Visit Assessment and Viewpoint Grounding but must undergo fresh Arrival Validation before completion.

\paragraph{Scene Notes: candidate evidence reuse.}
Scene Notes preserve attributed findings from Visit Assessment and Arrival Validation to support candidate selection across successive requests. For the current request, applicable notes can recover previously overlooked candidates and provide contextual evidence for evaluating existing candidates. Historical rejection records are reassessed against the current request and candidate view before affecting candidate eligibility. If the rejection remains supported, the corresponding snapshot is excluded from selection for the current request, while uncertain or conflicting findings are not used to restrict candidates. Thus, Scene Notes can supplement and refine candidate selection without overriding current-request exclusions or replacing fresh Arrival Validation for task completion.

\subsection{Cost-Aware Exploration (CAE)}
\label{sec:explorationcontrol}

When additional observations are needed, Cost-Aware
Exploration (CAE) selects an exploration frontier by
balancing its estimated potential against navigation cost.
We adopt the goal-conditioned frontier potential from
SCOPE~\cite{wang2026expandscopesemanticcognition}
and incorporate the executable path length to avoid
favoring promising but costly exploration targets.
For frontiers with valid potential estimates and reachable
navigation paths, the selection is formulated as
\begin{equation}
f_t^* =
\mathop{\arg\max}_{f\in\mathcal F_t^{\mathrm{valid}}}
\left[
\widehat V(f;q_k)-\lambda\widehat C(f)
\right],
\label{eq:frontiercost}
\end{equation}
where $\widehat V=V/5$ normalizes the inherited potential
score $V\in[0,5]$, and
$\widehat C=(C-C_{\min})/(C_{\max}-C_{\min})$
normalizes the executable path length over valid frontiers.
When all path costs are equal, $\widehat C$ is set to zero.
We use $\lambda=0.3$ to balance exploration potential
and travel cost. CAE applies only to frontier selection;
candidate investigation and historical revisits remain
unaffected. If no valid frontier is available, the
inherited selection is retained.

%% file: sec/4_exper.tex
\section{Experiments}\label{sec:records}

\subsection{Evaluation setting}\label{sec:evalprotocol}

\paragraph{Benchmarks and Evaluation Metrics.}
We evaluate PRUDENT-Nav on three benchmarks:
GOAT-Bench~\cite{Khanna_2024_CVPR},
HM3D-v2~\cite{yadav2023habitat},
and HM3D-OVON~\cite{yokoyama2024hm3d}.
GOAT-Bench evaluates lifelong navigation with
sequential goals specified by object categories,
language descriptions, or images.
We use 36 routes from the \texttt{val\_unseen}
split, comprising 278 subtasks (99 category,
91 description, and 88 image goals).
HM3D-v2 evaluates object-goal navigation over
a fixed set of object categories, while
HM3D-OVON extends the task to open-vocabulary
object goals.

We report success rate (SR) and success
weighted by path length (SPL), both in
percentages. For goal $i$, let $s_i$ denote
the success indicator, $p_i$ the traveled
distance, and $\ell_i$ the starting
shortest-path reference. The metrics are
defined as
\begin{equation}
\begin{split}
\mathrm{SR} &= \frac{100}{N}\sum_i s_i,\\
\mathrm{SPL} &= \frac{100}{N}\sum_i s_i
\frac{\ell_i}{\max(\ell_i,p_i)}.
\end{split}
\label{eq:evaluationmetrics}
\end{equation}
For GOAT-Bench, we additionally evaluate
success at radii $\tau\in\{1,0.25\}$ m,
where $s_i(\tau)=\mathbf{1}[d_i<\tau]$
and $d_i$ denotes the final navigable-path
distance to the admissible benchmark goal
viewpoints. For HM3D-v2 and HM3D-OVON,
we follow their respective benchmark
success criteria.

\paragraph{Implementation Details.}
We implement PRUDENT-Nav on top of 3D-Mem,
using GPT-4o as a frozen vision-language model
without fine-tuning. All in-house configurations
share the same underlying navigation and
evaluation interfaces. On GOAT-Bench, agent
state and accumulated memory are preserved
across successive subtasks within each route,
while ground-truth target annotations are
reserved exclusively for evaluation.
Within VGDL, Arrival Validation and Recovery
determines whether to accept the current goal
or initiate recovery based on post-arrival
observations, while benchmark success is
independently determined from the final
agent pose. We set the VSA distance parameter
to $\delta_{\mathrm{VSA}}=1$ m and the
cost weight in CAE to $\lambda=0.3$
throughout all experiments.
The VSA parameter is independent of the
evaluation radius. All component ablations
are conducted on our 3D-Mem reproduction
using the 1 m evaluation radius.
Each ablation is evaluated over sequential
subtasks, where navigation outcomes affect
subsequent starting poses and memory.

\subsection{Main Experimental Results}\label{sec:plannedperformance}

\begin{table}[!htbp]
\centering
\small
\setlength{\tabcolsep}{3pt}
\begin{tabular*}{\columnwidth}{@{\extracolsep{\fill}}lcc@{}}
\toprule
\multicolumn{3}{c}{\textbf{Evaluation radius: 1 m}} \\
\midrule
Method & SR $\uparrow$ & SPL $\uparrow$ \\
\midrule
ReEXplore~\cite{zhang2025reexploreimprovingmllmsembodied}
    & 59.80 & 42.50 \\
3D-Mem~\cite{yang20253dmem3dscenememory}
    & 69.10 & 48.90 \\
HIMM~\cite{li2026himmhumaninspiredlongtermmemory}
    & 72.80 & 56.10 \\
HGR~\cite{chen2026hypothesisgraphrefinementhypothesisdriven}
    & 72.40 & \underline{56.20} \\
ObsGraph~\cite{lee2026obsgraphhierarchicalobservationrepresentation}
    & 72.70 & 51.50 \\
SCOPE~\cite{wang2026expandscopesemanticcognition}
    & 73.70 & 53.50 \\
NavHarness (GPT-4o)~\cite{zhao2026navharnesslifelongembodiednavigation}
    & \underline{77.60} & \textbf{56.40} \\
MSGNav~\cite{huang2026msgnavunleashingpowermultimodal}
    & 66.52 & -- \\
SSTG-Nav~\cite{peng2026sstgnavmetricgroundedspatialsemantictopological}
    & 70.11 & 46.88 \\
\textbf{PRUDENT-Nav}
    & \textbf{81.65} & 55.50 \\
\midrule
\multicolumn{3}{c}{\textbf{Evaluation radius: 0.25 m}} \\
\midrule
Method & SR $\uparrow$ & SPL $\uparrow$ \\
\midrule
MSGNav~\cite{huang2026msgnavunleashingpowermultimodal}
    & 52.00 & 29.60 \\
SSTG-Nav~\cite{peng2026sstgnavmetricgroundedspatialsemantictopological}
    & \underline{64.53} & \underline{42.83} \\
\textbf{PRUDENT-Nav}
    & \textbf{78.42} & \textbf{53.50} \\
\bottomrule
\end{tabular*}
\caption{Comparison with state-of-the-art methods
on GOAT-Bench (\%).
Published results follow their respective
evaluation protocols.
NavHarness reports three-seed mean
$\pm$ s.d. on its GPT-4o subset.
MSGNav's 1 m SR is taken from its
threshold analysis.
SSTG-Nav employs goal-independent pre-survey,
navmesh-assisted execution, and
episode-macro aggregation.
Bold indicates the best reported result
within each evaluation radius.
Dashes denote unavailable results.}
\label{tab:plannedmain}
\end{table}

\begin{table}[!htbp]
\centering
\small
\setlength{\tabcolsep}{3pt}
\begin{tabular*}{\columnwidth}{@{\extracolsep{\fill}}lcc@{}}
\toprule
\multicolumn{3}{c}{\textbf{HM3D-v2}} \\
\midrule
Method & SR $\uparrow$ & SPL $\uparrow$ \\
\midrule
SG-Nav~\cite{yin2024sg}
    & 49.60 & 25.50 \\
DRIVE-Nav~\cite{gao2026drive}
    & 72.40 & \textbf{41.30} \\
MSGNav~\cite{huang2026msgnavunleashingpowermultimodal}
    & 74.10 & 33.40 \\
HarnessVLN~\cite{chen2026harnessvlnunifyingtrainingfreeembodied}
    & 76.00 & 37.90 \\
SysNav~\cite{zhu2026sysnav}
    & \underline{80.80} & 37.20 \\
\textbf{PRUDENT-Nav}
    & \textbf{81.10} & \underline{38.28} \\
\midrule
\multicolumn{3}{c}{\textbf{HM3D-OVON}} \\
\midrule
Method & SR $\uparrow$ & SPL $\uparrow$ \\
\midrule
DRIVE-Nav~\cite{gao2026drive}
    & 50.20 & \underline{32.60} \\
MSGNav~\cite{huang2026msgnavunleashingpowermultimodal}
    & 48.30 & 27.00 \\
HarnessVLN~\cite{chen2026harnessvlnunifyingtrainingfreeembodied}
    & \underline{59.30} & \textbf{36.60} \\
SysNav~\cite{zhu2026sysnav}
    & 54.90 & 26.10 \\
\textbf{PRUDENT-Nav}
    & \textbf{63.35} & 30.01 \\
\bottomrule
\end{tabular*}
\caption{Comparison with state-of-the-art methods
on HM3D-v2 and HM3D-OVON (\%).
Published results follow their respective
evaluation protocols.
Bold indicates the best reported result
for each metric within each benchmark.
Dashes denote unavailable results.}
\label{tab:hm3dmain}
\end{table}

\paragraph{Comparison with State-of-the-Art Methods on GOAT-Bench.}
As shown in Table~\ref{tab:plannedmain},
PRUDENT-Nav achieves the highest
reported SR among the compared methods, reaching 81.65\%
SR and 55.50\% SPL at the 1 m evaluation radius.
The improvement in success is consistent with the
verification-driven design: candidate assessment filters
proposals before execution, viewpoint grounding constructs
checking destinations, and fresh arrival validation
prevents completion based solely on remembered evidence.
However, the slightly lower SPL relative to NavHarness
suggests that reliable completion does not necessarily
produce the shortest navigation paths.Under the stricter 0.25 m criterion, PRUDENT-Nav retains
78.42\% SR and 53.50\% SPL, with only modest reductions
from its 1 m results. This indicates that most successful
final poses remain close to the benchmark targets,
consistent with the use of goal-conditioned checking
viewpoints.

\paragraph{Comparison with State-of-the-Art Methods on HM3D.}
As shown in Table~\ref{tab:hm3dmain},
PRUDENT-Nav achieves 81.10\% SR and 38.28\% SPL
on HM3D-v2, attaining the highest reported SR
among the compared methods and outperforming
SysNav by 0.30\% in SR.
Although its SPL remains below DRIVE-Nav,
PRUDENT-Nav achieves a favorable balance
between navigation success and path efficiency.
On the more challenging HM3D-OVON benchmark,
PRUDENT-Nav achieves 63.35\% SR and 30.01\% SPL,
surpassing the strongest reported SR of
HarnessVLN by 4.05\%.
While its SPL is lower than that of HarnessVLN,
the consistent SR advantages across both
benchmarks demonstrate the effectiveness of
PRUDENT-Nav in fixed-category and
open-vocabulary object navigation.
These cross-paper comparisons should be
interpreted with consideration of differences
in model backbones and evaluation protocols.

\subsection{Ablation Studies}
\label{sec:ablation}

\begin{table}[!htbp]
\centering
\footnotesize
\setlength{\tabcolsep}{2pt}
\renewcommand{\arraystretch}{1.08}
\begin{tabular*}{\columnwidth}{@{\extracolsep{\fill}}lcccrr@{}}
\toprule
Configuration & VGDL & CAE & DPEM
    & SR $\uparrow$ & SPL $\uparrow$ \\
\midrule
Baseline
    & -- & -- & -- & 69.78 & 49.79 \\
+ VGDL
    & $\checkmark$ & -- & -- & 74.46 & 40.61 \\
+ CAE
    & -- & $\checkmark$ & -- & 73.74 & 50.28 \\
+ VGDL + CAE
    & $\checkmark$ & $\checkmark$ & --
    & 77.70 & 51.44 \\
+ VGDL + DPEM
    & $\checkmark$ & -- & $\checkmark$
    & 78.78 & 53.97 \\
\textbf{PRUDENT-Nav}
    & $\checkmark$ & $\checkmark$ & $\checkmark$
    & \textbf{81.65} & \textbf{55.50} \\
\bottomrule
\end{tabular*}
\caption{Main component ablation on GOAT-Bench
at $\tau=1$ m. The baseline is our reproduced
3D-Mem. SR and SPL are reported in percentages.}
\label{tab:ablations}
\end{table}

\paragraph{Main Component Ablation.}
Table~\ref{tab:ablations} evaluates VGDL, CAE,
and DPEM on our reproduced 3D-Mem baseline.
VGDL improves SR by 4.68 points but reduces
SPL by 9.18 points, revealing an efficiency
trade-off. Adding CAE to VGDL increases SR
and SPL by 3.24 and 10.83 points,
respectively, mitigating this loss.
Further incorporating DPEM improves both
metrics by 3.95 and 4.06 points.
The full PRUDENT-Nav achieves 81.65\% SR
and 55.50\% SPL, exceeding the baseline
by 11.87 and 5.71 points, demonstrating
the complementary benefits of the three
modules.

\begin{table}[!htbp]
\centering
\small
\setlength{\tabcolsep}{4pt}
\renewcommand{\arraystretch}{1.08}
\begin{tabular*}{\columnwidth}{@{\extracolsep{\fill}}lrr@{}}
\toprule
Added components & SR $\uparrow$ & SPL $\uparrow$ \\
\midrule
\multicolumn{3}{@{}l}{\textit{Base: Baseline}} \\
+ Potential
    & 70.86 & 45.15 \\
+ Potential + Cost-aware
    & 73.74 & 50.28 \\
\midrule
\multicolumn{3}{@{}l}{\textit{Base: Baseline + CAE}} \\
+ VG
    & 75.90 & 41.89 \\
+ VG + AV
    & 76.26 & 41.77 \\
+ VA + VG + AV
    & 77.70 & 51.44 \\
\midrule
\multicolumn{3}{@{}l}{\textit{Base: Baseline + CAE + VGDL}} \\
+ Query Bank
    & 80.94 & 53.78 \\
+ Query Bank + Scene Notes
    & \textbf{81.65} & \textbf{55.50} \\
\bottomrule
\end{tabular*}
\caption{Within-module ablations on GOAT-Bench
at $\tau=1$ m. Each block incrementally adds
components to its specified base configuration.
Bold indicates the best result within each block.}
\label{tab:internalablations}
\end{table}

\paragraph{Within-Module Ablation.}
Table~\ref{tab:internalablations} examines the
internal designs of CAE, VGDL, and DPEM.
For CAE, incorporating cost awareness into
potential estimation improves SR and SPL
by 2.88 and 5.13 points, respectively,
highlighting the value of balancing exploration
potential against travel cost.
For VGDL, adding VA to the VG+AV configuration
increases SR by 1.44 points and SPL by
9.67 points, indicating the importance
of pre-visit assessment within the
verification loop.
For DPEM, Query Bank improves SR and SPL
by 3.24 and 2.34 points, while Scene Notes
provides further gains of 0.71 and 1.72
points. These results support the
complementary contributions of the two
memory sources.

\subsection{Impact of CAE on Exploration Effectiveness}

\begin{figure}[!htbp]\centering
\includegraphics[width=.74\linewidth]{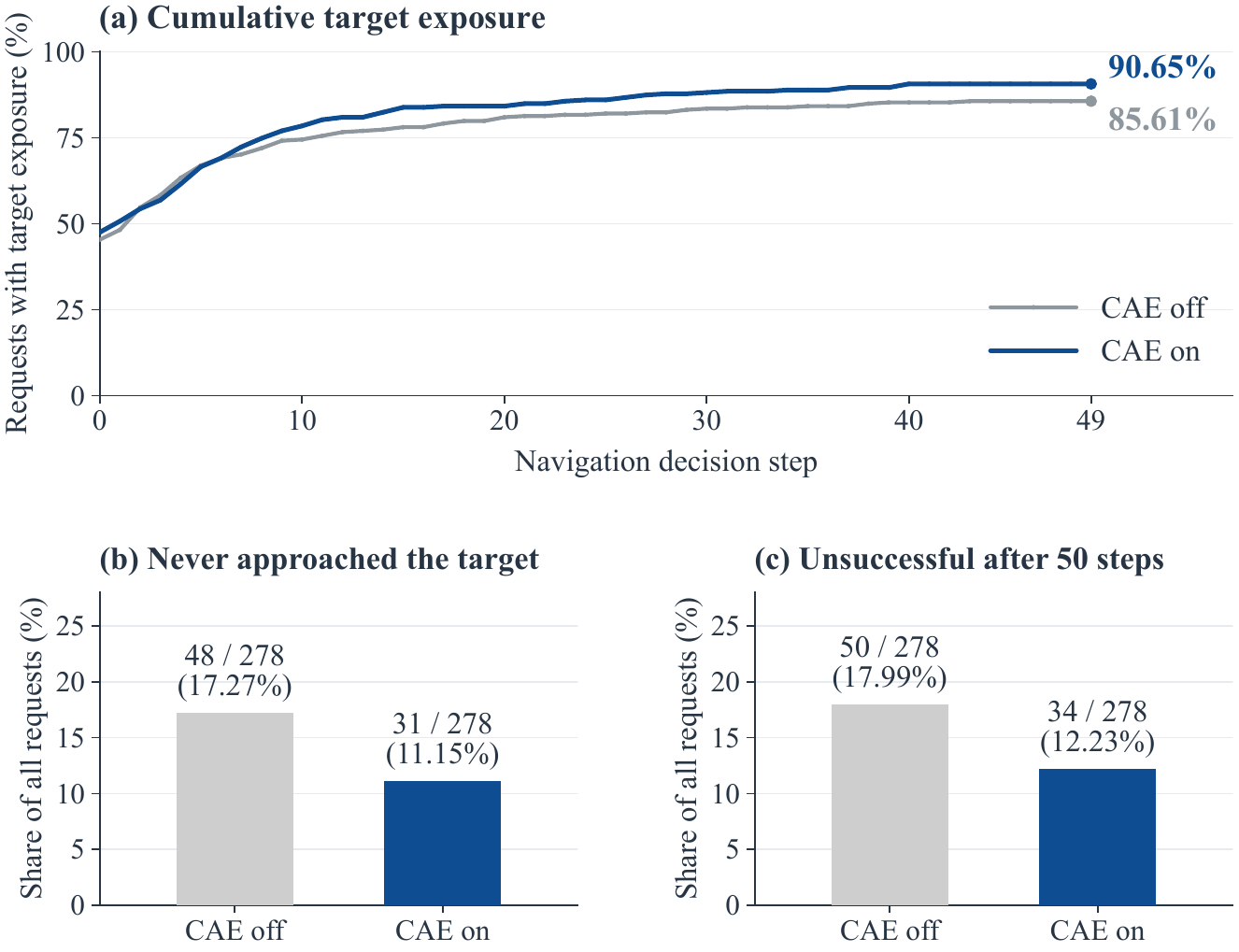}
\caption{Effect of Cost-Aware Exploration (CAE)
on target discovery and exploration efficiency.
(a) Cumulative percentage of requests in which
the target enters the agent's view across
navigation decision steps.
(b) Percentage of requests that never approach
within 1 m of the target.
(c) Percentage of unsuccessful requests reaching
the 50-step decision limit.
CAE consistently improves target exposure
while reducing unsuccessful exploration.}\label{fig:caediagnostics}
\end{figure}

\paragraph{Exploration Diagnostics.}
Figure~\ref{fig:caediagnostics} analyzes the
effect of CAE on target discovery and exploration.
As shown in Fig.~\ref{fig:caediagnostics}(a),
enabling CAE increases the number of requests
in which the target enters the agent's view
from 238 (85.61\%) to 252 (90.65\%).
Meanwhile, the number of requests that never
approach within 1 m of the target decreases
from 48 (17.3\%) to 31 (11.2\%), as shown
in Fig.~\ref{fig:caediagnostics}(b).
Furthermore, Fig.~\ref{fig:caediagnostics}(c)
shows that unsuccessful requests reaching the
50-step decision limit decrease from 50 (18.0\%)
to 34 (12.2\%).
These results suggest that CAE improves
exploration effectiveness by balancing
goal-directed potential with navigation cost,
enabling the agent to discover and approach
targets more frequently while reducing
prolonged unsuccessful exploration.
Nevertheless, target exposure does not
necessarily guarantee task completion,
highlighting the complementary role of
VGDL in validating candidate goals and
determining successful arrival.

\subsection{Qualitative Analysis}

\begin{figure}[!htbp]\centering
\includegraphics[width=.83\linewidth]{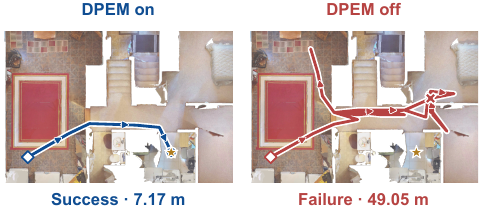}
\caption{\textbf{Reusing a previous boiler request.} Logged R8 paths on an offline scene render. Both runs use full VGDL with CAE off; the two DPEM sources are switched together. R4 requested the same described boiler, followed by three intervening requests. DPEM-on revisits its successful R4 stop (star), confirms with a fresh arrival view and succeeds after 7.17 m. DPEM-off travels 49.05 m and fails. Each run retains its own history; R8 starts are 0.10 m apart. The star in both panels marks the on-run R4 stop. Success radius: 1 m.}\label{fig:dpemreuse}
\end{figure}

\paragraph{Episodic Memory Reuse.}
Figure~\ref{fig:dpemreuse} illustrates how DPEM
improves navigation efficiency by reusing
experience from previous tasks.
When the boiler is requested again at R8,
the Query Bank retrieves the successful
stopping pose and heading recorded at R4.
With DPEM enabled, the agent directly
navigates to the remembered location and
successfully completes the task after
fresh arrival validation, traveling only
7.17 m. In contrast, without DPEM, the
agent repeatedly explores alternative
locations and fails to reach the target
within the decision budget, traveling
49.05 m.
This case demonstrates how reusing
previously successful navigation experience,
combined with goal-conditioned arrival
validation, can reduce redundant exploration
and improve navigation reliability and
efficiency across successive tasks.

%% file: sec/5_limitations.tex
\section{Limitations}

Our evaluation is conducted in simulated
environments with a frozen GPT-4o backbone,
relying on simulator-provided localization
and pathfinding. Robustness to real-world
localization errors and different vision-language
models remains unverified. Moreover, candidate
assessment and arrival validation depend on
visual evidence, which may be ambiguous under
occlusion or for visually similar objects.
Although recovery handles rejected or
inconclusive candidates, it cannot guarantee
successful completion. Finally, CAE relies on
estimated frontier potential and travel cost,
without guaranteeing globally optimal exploration.

%% file: sec/6_conclusion.tex
\section{Conclusion}

We presented PRUDENT-Nav, a verification-driven
harness for reliable lifelong embodied navigation.
VGDL connects candidate assessment, viewpoint
grounding, and arrival validation with
rejection-triggered search updates, while DPEM
supports cross-task experience reuse and CAE
balances exploration potential with navigation
cost. Rather than treating verification as
a terminal check, our framework uses its
outcomes to revise subsequent decisions.
Historical experience further informs navigation
without replacing fresh arrival evidence.
On GOAT-Bench, PRUDENT-Nav achieves
81.65\% SR and 55.50\% SPL, outperforming
the reproduced 3D-Mem baseline by 11.87
and 5.71 percentage points. It also achieves
the highest reported SR among the compared
methods on HM3D-v2 and HM3D-OVON.
Extensive ablations and behavioral analyses
demonstrate the complementary benefits of
the three mechanisms.

%% file: sec/7_llm.tex
\section*{LLM Usage Statement}
We used OpenAI Codex and DeepSeek primarily to assist with code implementation and debugging, and secondarily for manuscript refinement and figure and table preparation. All AI-assisted content was reviewed and finalized by the authors.